# What Can Vision-Language Models Assess from Work Zone Drive-By Video? A Checklist-Oriented Inspection Capability Analysis

**Linlin Zhang***
Post Doctoral Researcher
Department of Civil and Environmental Engineering
University of Missouri, Columbia, Missouri, 65211
ORCID: https://orcid.org/0009-0004-8291-6676
Email: linlinzhang@missouri.edu

**Connor Joyce**
Research Assistant
Department of Electrical Engineering and Computer Science
University of Missouri, Columbia, Missouri, 65211
ORCID: https://orcid.org/0009-0001-0331-8909
Email: cpjtdx@missouri.edu

**Sowmya Guda**
Research Software Engineer
Department of Electrical Engineering and Computer Science
University of Missouri, Columbia, Missouri, 65211
https://orcid.org/0009-0003-3853-8666
Email: sghmy@missouri.edu

**Kobina Korankye**
Master’s Student
Department of Electrical Engineering and Computer Science
University of Missouri, Columbia, Missouri, 65211
Email: kk692@missouri.edu

**Yaw Adu-Gyamfi**
Associate Professor
Department of Civil and Environmental Engineering
University of Missouri, Columbia, Missouri, 65211
https://orcid.org/0000-0002-1924-9792
Email: adugyamfiy@missouri.edu

**Praveen Edara**
Chair, Professor, P.E.
Department of Civil and Environmental Engineering
University of Missouri, Columbia, Missouri, 65211
https://orcid.org/0000-0003-2707-642X
Email: edarap@missouri.edu

Total Number of Pages: 20

*Corresponding Author

# ABSTRACT

**Objectives:** Highway work zone inspection remains manual and checklist-driven, and it is unclear which checklist items can be assessed from visual evidence alone. This study evaluates the capabilities and limits of vision-language models (VLMs) for checklist-based inspection of temporary traffic control, using the 65-item Missouri Department of Transportation (MoDOT) Work Zone Inspection Checklist as the task specification.

**Methods**: Drive-by video inspection is formulated as a checklist-filling task. A per-item feasibility analysis routes every item to one of four modules combining open-vocabulary segmentation and tracking, reference-based device classification, a locally run open-weight VLM, and a deterministic logic layer; measurement-dependent items are deferred to human review by design. Evaluation used video from three active work zones against three-annotator ground truth (138 rated item-instances), with inter-annotator agreement as the reference.

**Findings**: The system decided 76 percent of rated item-instances and agreed with the annotator majority on 75.5 percent of those. On two of three zones, system-majority agreement (kappa 0.82 and 0.57) fell within the human band (0.56 to 0.86); the third zone fell below it (0.33) because applicability gates asserted verdicts on devices absent from the scene. The single critical false-compliant verdict arose from a revision intended to raise coverage, propagating through checklist logic from a non-critical to a critical item.

**Novelty**: This study contributes a per-item feasibility analysis of a complete agency checklist under single-pass video, a checklist-first framework treating deferral as an intended output, and an evaluation protocol separating coverage, accuracy, and false-compliant errors.

**Practical Applications:** Transportation agencies can use the framework to pre-fill inspection checklists from drive-by video on agency-operable hardware, and the results indicate that deferral rate should be managed as a safety parameter when compliance records are automated.

# INTRODUCTION

Highway work zones are a persistent safety concern on U.S. roadways. National work zone crash data from NHTSA FARS show that fatal work zone crashes increased from 658 in 2015 to 763 in 2024 and reached a peak of 880 in 2021. Work zone fatalities also increased from 718 in 2015 to 850 in 2024, with a peak of 963 in 2021 (National Work Zone Safety Information Clearinghouse, n.d.). FHWA notes that some crashes occurring within work zones may not be identified as work zone related in crash reports (Federal Highway Administration, n.d.-f). Industry survey results also suggest that vehicle intrusions into highway work zones are recurring events. In the 2026 AGC and HCSS national survey, 60 percent of highway contractors reported at least one crash involving a moving vehicle in their work zones during the preceding year, and nearly one third reported five or more (Associated General Contractors of America and HCSS 2026). These safety concerns motivate continued attention to how work zones are installed, maintained, inspected, and improved over time.

Work zones are essential to roadway construction and maintenance, but they create temporary, changing environments in which lane configurations, traffic patterns, driver expectations, and temporary traffic control (TTC) device placement may all change over a project. The proper installation, deployment, visibility, and maintenance of TTC devices, such as signs, cones, barriers, and arrow boards, are directly related to safety and mobility. Because these devices warn, guide, channelize, and separate road users from work activities, regular inspection is essential for protecting both road users and workers. In this context, the MUTCD recommends routine daytime and nighttime inspections of TTC elements to ensure that devices remain consistent with the TTC plan and effective for road users and workers (Federal Highway Administration 2023).

In practice, work zone inspection remains largely manual, field-based, and documentation oriented. Federal regulations require project-level TTC plans to be consistent with MUTCD Part 6 and require personnel involved in work zone inspection and enforcement to be trained (Federal Highway Administration, n.d.-a). State DOTs then operationalize these requirements through traffic control manuals, standard plans, inspection forms, checklists, and documentation procedures (Federal Highway Administration, n.d.-b). Several state agency practices illustrate this manual field-review model. VDOT, TxDOT, Caltrans, MoDOT, and CDOT provide examples of checklist forms, recurring traffic control inspections, drive through reviews, deficiency documentation, and follow up actions (Federal Highway Administration, n.d.-d; Texas Department of Transportation 2026; California Department of Transportation 2021; Missouri Department of Transportation, n.d.-a; Colorado Department of Transportation 2009). Although procedures vary, current inspection still depends heavily on trained personnel visually interpreting field conditions and documenting results.

Transportation agencies have also adopted digital and intelligent tools to support work zone management and operations. FHWA’s Work Zone Data Exchange (WZDx) standardizes how work zone information is shared among agencies and transportation applications (Federal Highway Administration, n.d.-e). Smart work zone technologies support sensing, driver warning, speed management, and enforcement in and around work zones (Federal Highway Administration 2021). Automated speed enforcement systems identify drivers exceeding posted work zone speed limits (Federal Highway Administration 2017). At the state level, agencies such as Iowa DOT use intelligent work zone applications to warn drivers of changing conditions (Iowa Department of Transportation 2026). A systematic review also groups work zone safety technologies into speed reduction, intrusion warning, and human machine interaction detection systems (Nnaji et al. 2020). These technologies advance data exchange, monitoring, traveler information, and enforcement, but they do not interpret visual evidence against item-level checklist requirements, so checklist assessment still relies primarily on human interpretation.

Advanced technologies, including computer vision, have made substantial progress in work zone perception, particularly in detecting work zone presence, recognizing TTC devices, segmenting work zone objects, and supporting autonomous driving applications. Recent datasets and benchmarks, such as ROADWork (Ghosh et al. 2025), were developed to support work zone understanding for automated driving and show that work zones are visually complex environments for foundation models. Open-vocabulary detection and promptable segmentation models further help localize work zone devices, but detection or segmentation alone does not address checklist-level questions. A detector may identify a cone, sign, or arrow board, but inspection requires determining whether the device is visible, clean, properly placed, unobstructed, continuous, aligned, maintained, or compliant with the intent of the TTC plan (Missouri Department of Transportation, n.d.-c, n.d.-a).

Vision-language models (VLMs) provide a promising approach for item-level work zone inspection because many checklist requirements can be reformulated as image-based visual questions. For example, inspection items may ask whether signs are clean, whether channelizers meet quality standards, or whether a buffer space is clear. Such items require visual interpretation and language-based reasoning beyond detection, and related construction safety studies suggest that VLMs may support checklist-based visual assessment (Adil et al. 2025; Chen and Zou 2026). However, work zone inspection checklists are heterogeneous, and not all items can be evaluated from image content alone. Some items require semantic interpretation of the traffic control setup, while others require geometric, spatial, temporal, or plan-based information, such as sign spacing, mounting height, lateral clearance, or consistency with the approved TTC plan. Therefore, the key question is which checklist items can be reliably assessed from visual evidence, which should be deferred, and what additional evidence is needed when VLMs alone are insufficient.

To address this gap, this study investigates the capabilities and limitations of VLMs for checklist-based highway work zone inspection. Using the MoDOT Work Zone Inspection Checklist as the task framework, the study formulates drive-by video inspection as a checklist-filling task, maps checklist items to image-based visual questions, and evaluates VLM-supported visual observations. The study further distinguishes among items that can be answered from visual evidence, items requiring human review under uncertainty, and items deferred by design because they require measurement or external context. The study is not intended to present a fully automated work zone compliance system. Instead, it provides a checklist-oriented capability analysis of the VLM pathway. The broader project also includes stereo-camera-based 3D reconstruction, bird’s-eye-view (BEV) visualization, GNSS-based localization, and map projection to support geometry-dependent checklist items. However, these spatial outputs are discussed only as a supporting pathway for future hybrid inspection.

This study makes three main contributions to checklist-oriented VLM assessment for highway work zone inspection as follows:

1. We formulate work zone TTC inspection from drive-by video as a checklist-filling task using the 65-item MoDOT Work Zone Inspection Checklist. We provide a per-item feasibility analysis of the complete checklist under a single forward-facing pass. Each item is classified by its evidence requirement, and the analysis is encoded as an executable evidence map, making the boundary between answered and deferred items explicit before video processing.

2. We present a checklist-first framework in which every item is statically routed to one of four processing modules. The framework combines open-vocabulary segmentation and tracking, reference-based device classification, and a locally run open-weight VLM. Verdict mapping, applicability gating, and not-applicable cascades are handled by a deterministic logic layer. The system treats deferral to a human inspector as an intended output, avoids asserting safety-critical items as compliant under uncertainty, and runs on transportation-agency-operable hardware without cloud services.

3. We contribute a three-annotator ground-truth study across three work zones and an evaluation protocol that reports coverage, accuracy on decided items, and violation-conditioned false-compliant rate as separate measures. Human inter-annotator agreement serves as the reference for automated performance, and the results identify where annotator disagreement and false-compliant errors arise in checklist-based visual assessment.

The remainder of this paper reviews related work, presents the methodology, and reports the results, followed by discussion, limitations, and future work.

# LITERATURE REVIEW

## Characterizing the Inspection Task: Work Zone Field Review and Checklist Practices

Prior work on work zone evaluation has often emphasized traffic performance and safety effects rather than field inspection. In this area of research, work zone performance is commonly examined through indicators such as crashes, speeds, travel time, queues, delay, exposure, and related operational measures (Federal Highway Administration 2011). These measures characterize how a work zone affects traffic, but they do not indicate whether TTC devices satisfy item-level inspection requirements.

Recent data-driven work has extended performance evaluation through probe vehicle, Bluetooth, National Performance Management Research Data Set, and connected vehicle data (Federal Highway Administration 2013, 2019; Haseman et al. 2010; Federal Highway Administration 2020; Sakhare et al. 2026; Edara 2009), but this evidence differs from the field observations needed to judge checklist conformance.

Checklist-based field inspection represents a more specific evaluation problem. Rather than estimating aggregate traffic outcomes, it asks whether the field implementation of TTC matches agency standards, project plans, and acceptable device condition. State agency practices show that this task is commonly implemented through field reviews, inspection forms, deficiency documentation, and follow-up actions (Federal Highway Administration, n.d.-d; Texas Department of Transportation 2026; California Department of Transportation 2021; Colorado Department of Transportation 2009; Federal Highway Administration, n.d.-c). The MoDOT Work Zone Inspection Checklist provides the item-level task framework used in this study by organizing field expectations by work zone area and device type (Missouri Department of Transportation 2024, n.d.-c).

Taken together, these practices define checklist-based work zone inspection as an item-level, evidence-dependent field evaluation task. Unlike traffic performance assessment, checklist inspection requires judging whether specific TTC devices and work zone areas satisfy documented requirements. The task is heterogeneous because checklist items depend on different forms of evidence, including visible device condition, semantic interpretation, geometric measurement, temporal observation, and comparison with project plans. This heterogeneity provides the basis for evaluating which checklist items can be supported by image-based visual assessment and which require additional information.

## Building the Evidence Base: Digital and Vision-Based Work Zone Technologies

Once the inspection task is defined, the next question is what evidence existing technologies can provide. WZDx standardizes work zone activity information and supports situational awareness, but it does not assess TTC device condition or item-level conformance (Federal Highway Administration, n.d.-e; Kapitanov 2022). Smart work zone and safety technologies support speed reduction, intrusion warning, worker alerting, and traffic monitoring, but they provide operational information rather than determining whether a multi-item inspection rubric has been satisfied (Federal Highway Administration 2021; Nnaji et al. 2020; Iowa Department of Transportation 2026).

Digital documentation tools are closer to inspection because they structure how field observations, forms, photographs, and videos are recorded, but they preserve evidence for human review rather than interpret it. Agencies thus already recognize written and visual records as inspection evidence, while checklist-based judgment remains largely manual (Virginia Department of Transportation 2011; Missouri Department of Transportation, n.d.-b).

Computer vision research has developed methods for extracting visual evidence from work zone imagery, including camera-based work zone detection, traffic control device recognition, and geolocation in video datasets. These studies demonstrate that vehicle-mounted imagery can provide scalable work zone evidence, but the dominant task is often detecting work zone presence or object presence rather than evaluating inspection quality (Dehman and Farooq 2021; Shi and Rajkumar 2021; Abodo et al. 2018).

Recent datasets and foundation models further expand this visual evidence layer. ROADWork provides fine-grained work zone annotations and scene descriptions, and its benchmark results indicate that generic foundation models may underperform in work zone scenes without domain adaptation. RoSA complements this direction by focusing on road construction zone segmentation for autonomous driving. Promptable segmentation and open-vocabulary detection models, including SAM 3, GLIP, and Grounding DINO, can help localize checklist-relevant objects and regions from text or visual prompts. Yet these methods still produce evidence rather than final inspection decisions (Ghosh et al. 2025; Kim et al. 2025; Kirillov et al. 2023; Ravi et al. 2025; Carion et al. 2026; Li et al. 2022; Liu et al. 2024).

Digital systems can organize work zone information, and vision models can localize objects or regions. However, checklist assessment still requires interpretation of whether the available evidence is sufficient for a particular inspection item.

## Interpreting Visual Evidence: VLMs for Item-Level Inspection Reasoning

While digital and vision-based technologies can provide visual evidence from work zone images and videos, checklist-based inspection also requires interpreting that evidence in relation to written requirements. VLMs provide a potential mechanism for this task because they can process visual inputs together with natural language questions, descriptions, and rules.

In work zone research, recent VLM applications have mainly supported vehicle-oriented tasks rather than agency inspection. Martinez-Sanchez et al. (2026) developed an onboard system for active work zone detection and temporary speed limit recognition, while Liao et al. (2025) showed that long-tail, irregular, and dynamic work zone layouts can challenge VLM-based trajectory planning. Construction safety compliance provides a closer methodological analog because it evaluates images against written safety rules. Recent studies have used VLMs to convert safety guidelines into contextual queries, support ontology-enriched compliance checking, and benchmark construction safety inspection tasks involving scene description, safety-rule question answering, and visual grounding (Adil et al. 2025; Chan et al. 2025; Chen and Zou 2026). Together, these studies show that VLMs can support rule-oriented visual reasoning when the task is structured around image evidence and written requirements.

At the same time, VLM safety studies point to limitations directly relevant to work zone inspection. Current VLMs can describe scenes and flag visually apparent hazards, but they remain less reliable for precise spatial relationships, geometric reasoning, and measurement-dependent compliance (Hussain et al. 2026). Rather than asking a VLM to issue direct compliance verdicts for all checklist items, a more defensible approach is to use VLMs for structured visual observations, preserve uncertainty when evidence is incomplete, and defer items that require geometry, temporal context, or external plans.

## Remaining Gap: Checklist-Oriented VLM Capability Analysis

Agency inspection programs define field review practices, digital and vision-based technologies supply work zone records and visual evidence, and VLM studies show the potential to interpret images against written requirements, but these streams remain loosely connected. No existing study establishes an item-level framework for what visual evidence can support, what should be deferred, and what additional information checklist assessment requires. This gap motivates the capability analysis developed in this study.

# METHODOLOGY

## Study Scope and Inspection Task Definition

The inspection task is defined as follows: a single forward-facing drive-by pass of a highway work zone is processed into a pre-filled MoDOT Work Zone Inspection Checklist (updated February 19, 2025). For each checklist item, the system produces one of four verdicts (yes, no, not applicable, or needs-human) together with linked visual evidence consisting of frames, localized crops, and timestamps. The needs-human verdict is a designed output rather than a failure state; it is the intended response whenever the input pass does not support a reliable compliance determination. Figure 1 shows a completed checklist item together with its linked evidence record.

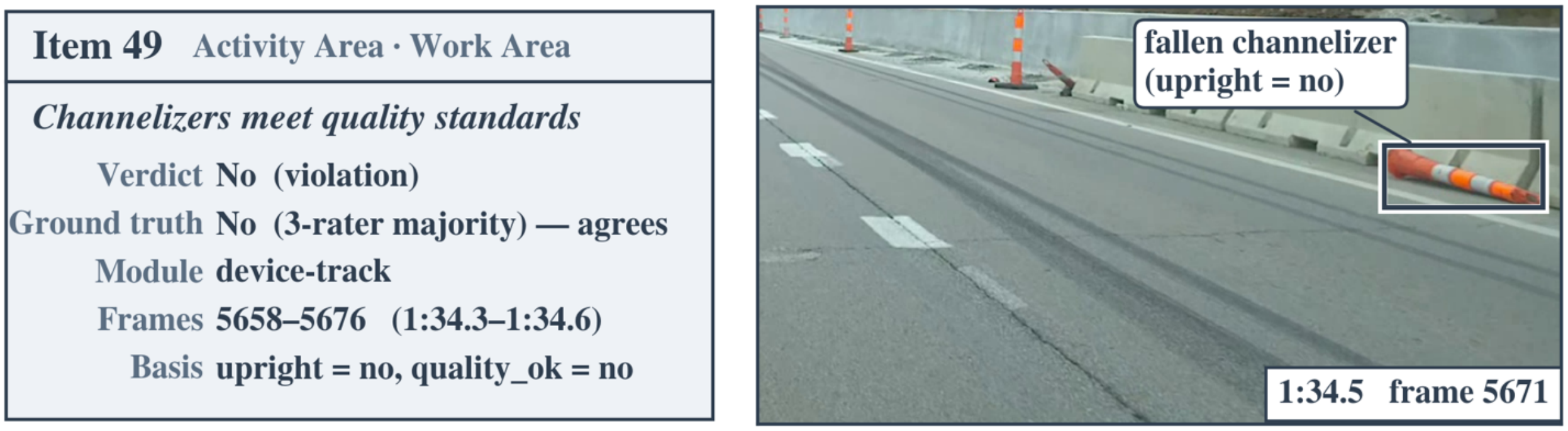

**FIGURE 1 A completed checklist item with its linked evidence. The device-track module judged a fallen channelizer as a quality violation, in agreement with the three-annotator majority; the evidence record identifies the track, frame range, and timestamp.**

The checklist serves as the task specification. Its items are heterogeneous, spanning device presence, per-device quality, semantic correctness of signage, metric geometry with regulated tolerances, and temporal or behavioral judgments, and no single model class addresses all categories, which motivates the modular framework below. The study is framed as a feasibility and task-definition investigation identifying which checklist-item classes can be answered reliably from a single pass and which must be deferred by design.

## Checklist Feasibility Analysis and the Evidence Map

A per-item feasibility analysis was conducted for the full checklist. Each item was assigned to one of five classes: qualitative judgments answerable from appearance; semantic-rule items answerable from sign content and checklist logic; along-track metric items, such as lengths and spacings traversed by the pass; short-precision metric items, such as heights and lateral clearances with tight regulated tolerances; and items unobservable from a single pass, including temporal behavior, device function over time, and metadata absent from the video. In the evaluation protocol, these evidence classes are summarized by four scoring tags: qualitative for items answerable from appearance or sign content, hybrid for items that pair a visually judgeable component with a measurement-dependent component, pure measurement for metric items, and structural for roll-up rows computed from other items.

The analysis is encoded in an evidence map, a structured per-item contract that records each checklist item's feasibility class, assigned processing module, visual questions, verdict-mapping mode, gating conditions, and criticality flag. The evidence map is executed directly by the framework, functioning as both documentation and executable configuration. The resulting scope is deliberate: qualitative and semantic items are answered, metric items are characterized but deferred, and unobservable items are reported explicitly rather than estimated.

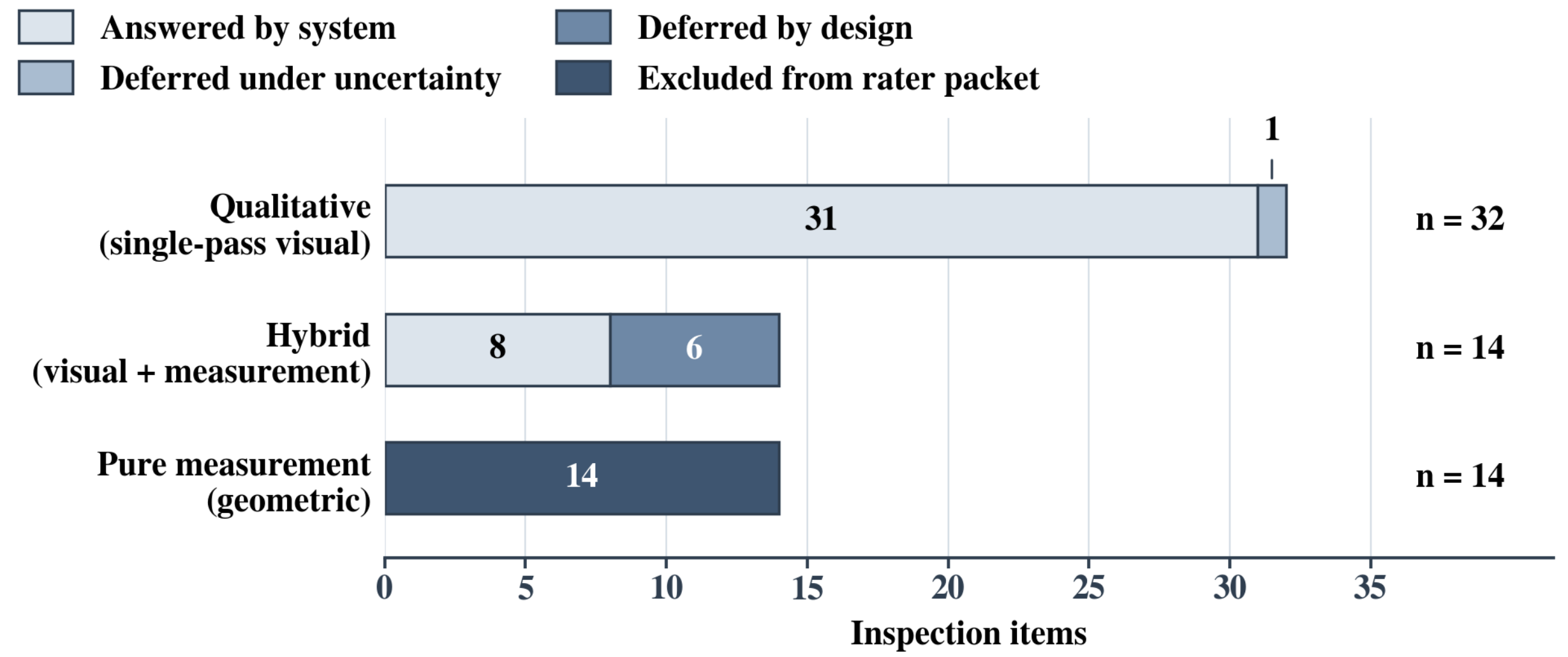

**FIGURE 2 Inspection items by feasibility class and system disposition; dispositions shown are for Zone 1.**

## Proposed Framework

### *Overall Structure*

The framework is checklist-first: execution is driven by the checklist rather than by the video content. Each item is statically routed to exactly one processing module, so every verdict has a fixed, inspectable provenance. For any answer on the completed form, the module that produced it, the evidence it consumed, and the mapping from observation to verdict are determined before the video is processed.

This contrasts with learned relevance selection, in which a model dynamically selects which regulatory clauses apply to a scene. For an auditable record, a deterministic item-to-evidence-to-verdict mapping lets a reviewer trace each verdict without reconstructing model selection behavior.

Four modules partition the checklist. The rule module answers items resolvable from checklist logic alone, including not-applicable cascades and conditional gates. The zone-conditioned visual assessment module poses scoped VLM questions over frames extracted from the relevant time window. The device-track assessment module evaluates quality, displayed state, and counts over tracked device instances. The geometric module is assigned physical-measurement items, including speed-table-dependent lengths and spacings, and routes them to the needs-human verdict by design in this study.

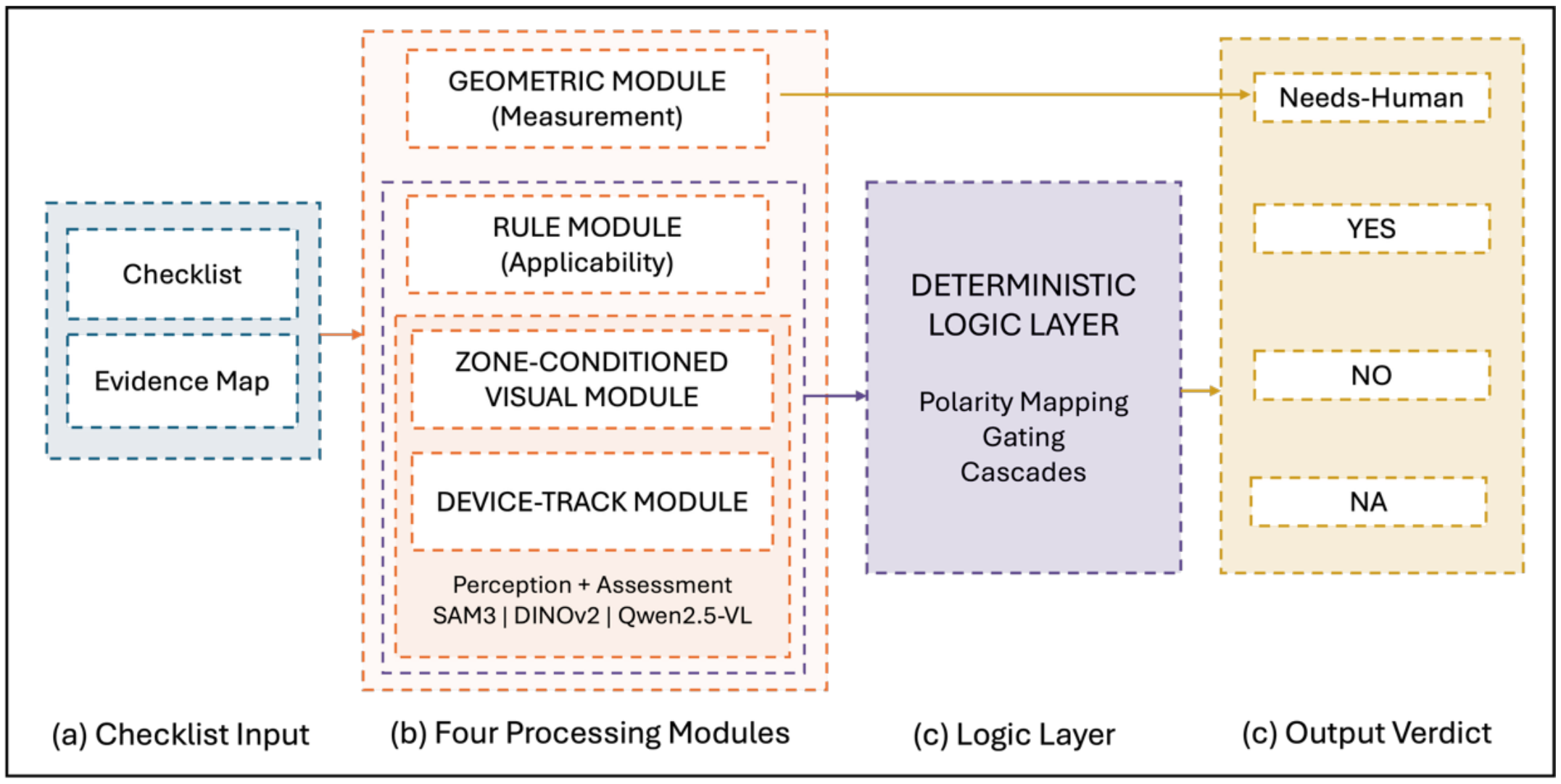

**FIGURE 3 Framework overview: checklist items routed to processing modules producing verdicts with linked evidence.**

### *Perception: Device Segmentation and Tracking*

The perception layer uses SAM 3 (Carion et al. 2026), an open-vocabulary promptable concept segmentation model with a memory-based video tracker, to localize TTC device classes from short noun-phrase prompts. Track-level assessment is applied to classes for which tracking is reliable, including channelizers, work vehicles, and arrow boards. This promptable approach suits work zones because TTC devices form a long-tailed domain with regional variants, vendor-specific hardware, and improvised field configurations: unlike a closed-vocabulary detector requiring retraining for new classes, SAM 3 allows the vocabulary to be specified at inference time. The resulting instance masks also support the stereo measurement pathway by isolating the device pixels whose depth is queried.

Video is processed at full capture resolution (1920 by 1200 pixels) in fixed-length chunks of 200 frames, with a temporal overlap of 30 frames between adjacent chunks to support cross-chunk identity association. The chunk length is bounded by GPU memory on the inference hardware. Concept prompts are issued on the first frame of each chunk and propagated forward by the tracker through the remaining frames. Track-level evidence is constructed by associating each device’s identity across frames and adjacent chunks and sampling localized crops from the resulting track for VLM assessment, so that a single physical device receives one assessment regardless of the number of frames in which it appears.

A recall characterization informs the routing. Class-prompted detection is biased toward canonical, upright device appearances, so defective or non-canonical devices may be under-detected. This bias is important for compliance inspection because overturned channelizers, non-functioning displays, and other abnormal conditions are among the deficiencies the checklist is intended to record. Accordingly, classes with reliable tracks are routed to the device-track assessment module, while classes with weak detection recall, including signs and message boards, are addressed through zone-conditioned whole-frame questions. The zone-conditioned path also serves as a scene-level fallback because whole-frame questions do not depend on the detector having proposed the device.

Because SAM 3 provides prompt-based localization and tracking rather than fully reliable checklist-level type and state labels, tracked instances are further classified using a reference-based DINOv2 (Oquab et al. 2024) feature approach. Crops from each track are embedded and assigned to the nearest reference exemplar, providing an auditable device type or state label without training a new classifier on the evaluation zones.

The pipeline is deterministic end to end: segmentation prompts, routing, gating, and greedy VLM decoding are fixed, so repeated processing of the same video yields an identical checklist output. Determinism is treated as a design requirement for an auditable compliance record rather than as a reported result. The perception and classification layers are evaluated through their effect on the checklist-level measures defined below, not as separately benchmarked components.

### *Visual Assessment*

Visual assessment uses Qwen2.5-VL-7B-Instruct (Bai et al. 2025), an open-weight vision-language model run locally on a single workstation GPU. The choice of an open-weight model at the 7B scale is deliberate for the application setting: inference runs on agency-controlled hardware, so imagery containing workers and license plates does not leave local infrastructure; the model version can be pinned for reproducible inspection records; and the compute footprint corresponds to hardware a transportation agency can plausibly operate. Inference uses deterministic greedy decoding with a 200-token response cap and bfloat16 precision, so repeated runs over the same evidence yield identical observations. For flashing electronic displays, such as arrow boards and portable changeable message signs, the model is supplied short video clips rather than static frames: each clip spans approximately 6.5 seconds around the device's closest approach, is sampled to at most 24 frames, and is resized to 1,280-pixel width. Clip input was adopted because static frames may sample arbitrary phases of the flash duty cycle and produce spurious dark-lamp observations.

The VLM is restricted to direct observable questions and does not produce the checklist verdict. It reports what is visible in the frame, and a per-item mode field encoding the item's polarity deterministically maps the observation to the verdict. This separation addresses polarity inversion, which arises when items are phrased as compliance judgments: some items pass when a condition is present and others pass when it is absent, and errors in that mapping invert verdicts. Assigning the polarity mapping to the deterministic layer removes the model from that decision.

Visibility is treated as a first-class output. Every VLM response includes an explicit subject-visibility field, and a subject not visible in the frame maps to an unclear observation and subsequent deferral rather than to a negative answer, preventing the conflation of absence with non-visibility. Prompts describe structural cues such as mounting configuration and geometry rather than surface texture, which proved counterproductive during development. Each item is evaluated against nine frames at evenly spaced timestamps within its zone-map time window. All VLM outputs are structured JSON.

### *Checklist Logic and Gating*

A deterministic logic layer implements the checklist's internal structure. Cascade items, which the form instructs to answer yes when all responses in a section are not applicable, are computed from the verdicts of their section. Conditional gates handle items whose applicability depends on observed context: an item whose antecedent condition was not observed resolves to not applicable, and zone-type conditions determine which checklist sections apply. Gating is applied to the structured VLM outputs after inference rather than incorporated into the prompts, so that the raw observations remain auditable before any transformation by checklist logic.

### *Conservative Treatment of Critical Items*

Items designated for immediate corrective action are never automatically asserted compliant under uncertainty. Ambiguity in the underlying observation, including low subject visibility, an unclear model response, or evidence near a decision boundary, routes the item to needs-human with the collected evidence attached. This exchanges coverage for reliability, and the resulting relationship is reported rather than optimized away, because in a safety audit an incorrect compliant verdict and an unnecessary deferral do not carry the same cost.

### *Pathway to Metric Measurement*

Although the geometric module defers all measurement items in this study, the framework defines a pathway for future measurement-based checklist assessment. The instrumented capture platform records synchronized video, stereo depth, GNSS, and trajectory information, so each frame carries a timestamp and estimated geographic location. After segmentation and device classification, TTC device masks, lane markings, and road-edge evidence can be associated with the corresponding 3D point cloud to support item-level measurements such as installation height, lateral position, and along-road spacing, providing the spatial evidence needed for measurement-dependent checklist items.

Figure 4 illustrates this supporting spatial pathway for one work zone segment: a raw BEV evidence overlay preserving reconstructed evidence in metric space, a MUTCD-style BEV visualization converting the same evidence into a simplified inspection-oriented layout, a stereo-camera-based 3D reconstruction, and a GNSS-aligned map projection placing detected TTC elements and the vehicle trajectory onto satellite imagery. Figure 5 shows a frame-level segmentation example, illustrating how image-level masks link 2D detections with 3D reconstruction.

The deferral policy carries over unchanged when measurement is enabled. Every measured quantity carries an error estimate, and any measurement whose distance to its regulatory threshold is smaller than that error routes to needs-human, so tolerance-boundary cases are never silently asserted. No measured verdict enters the checklist until its measurement class has been validated against independent physical ground truth.

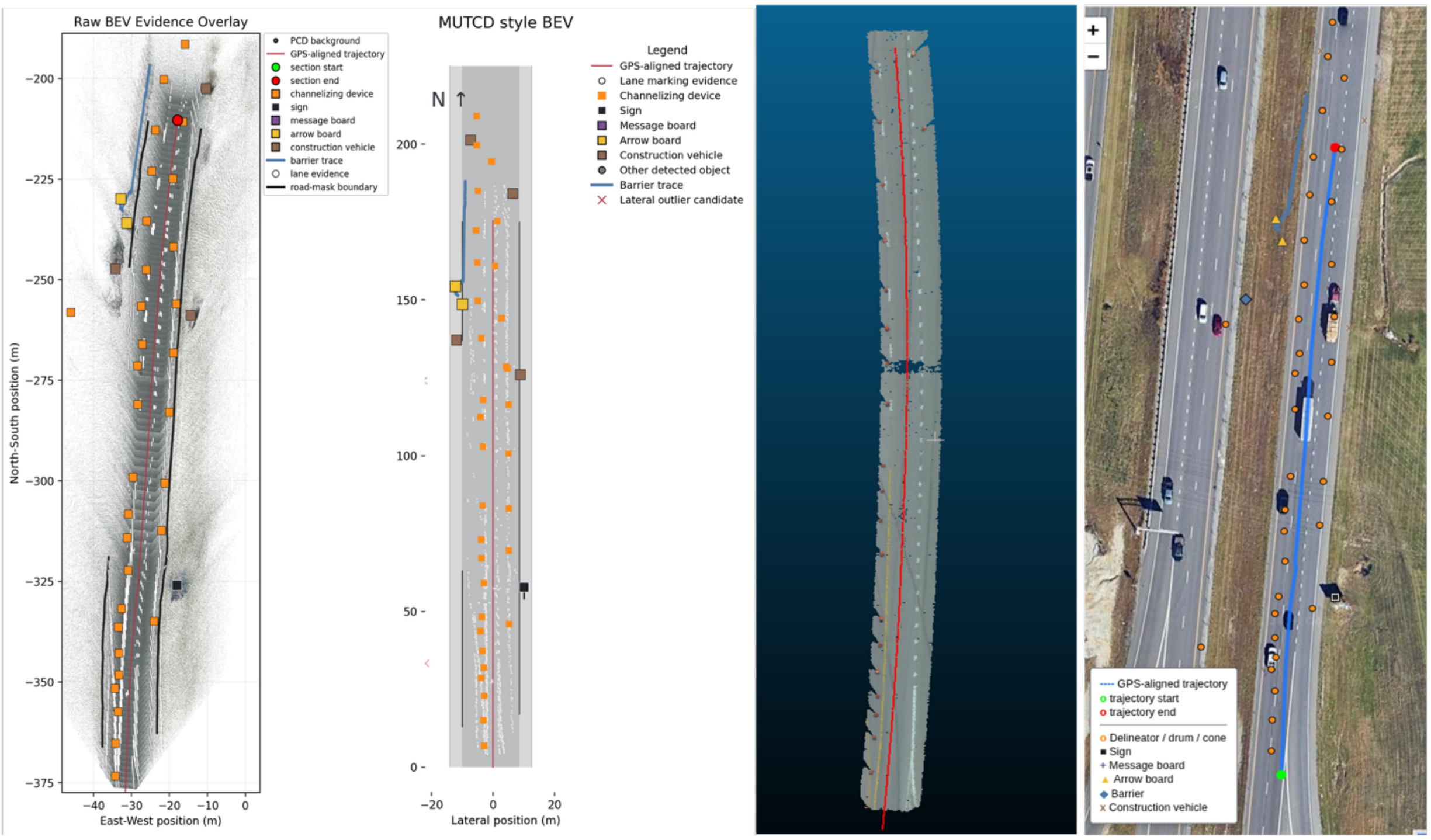

(a) (b) (c) (d)

**FIGURE 4 Supporting spatial evidence from one work zone segment: (a) raw BEV evidence overlay; (b) MUTCD-style BEV visualization; (c) stereo-camera-based 3D reconstruction; and (d) GNSS-aligned map projection of detected TTC elements and vehicle trajectory.**

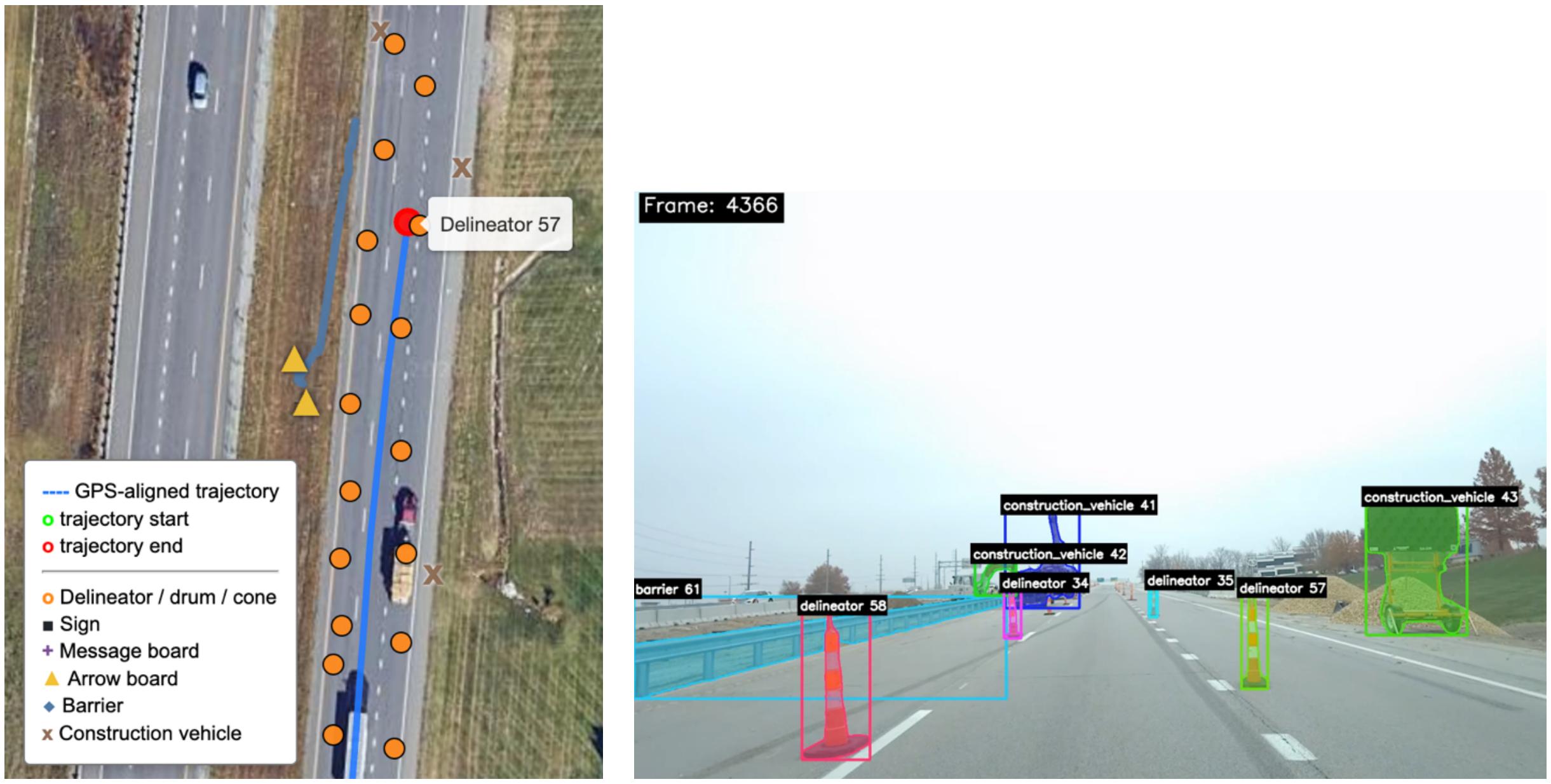

(a) (b)

**FIGURE 5 Example of Frame-level map and segmentation evidence: (a) selected frame location on the GNSS-aligned map; and (b) corresponding SAM 3 segmentation result.**

## Data Collection and Ground Truth Annotation

Two capture tiers are used, matched to the two tiers of the task. The development work zone was captured with a dash-mounted, forward-facing Stereolabs ZED X stereo camera recording 1920 by 1200 pixel video per view at 60 frames per second during a single drive-by pass, spanning the full extent of the zone from advance warning through termination (185 seconds, 11,104 frames). The stereo rig is the instrumented capture path for the metric-measurement pathway; only the left view is used here. Two additional work zones were captured with consumer action cameras recording monocular 4K video. The two tiers are interchangeable for the rated items evaluated here because no evaluated item consumes depth. Figure 6 shows the vehicle-mounted data collection platform, including the ZED X stereo camera and GNSS receiver used to collect work zone video and spatial evidence.

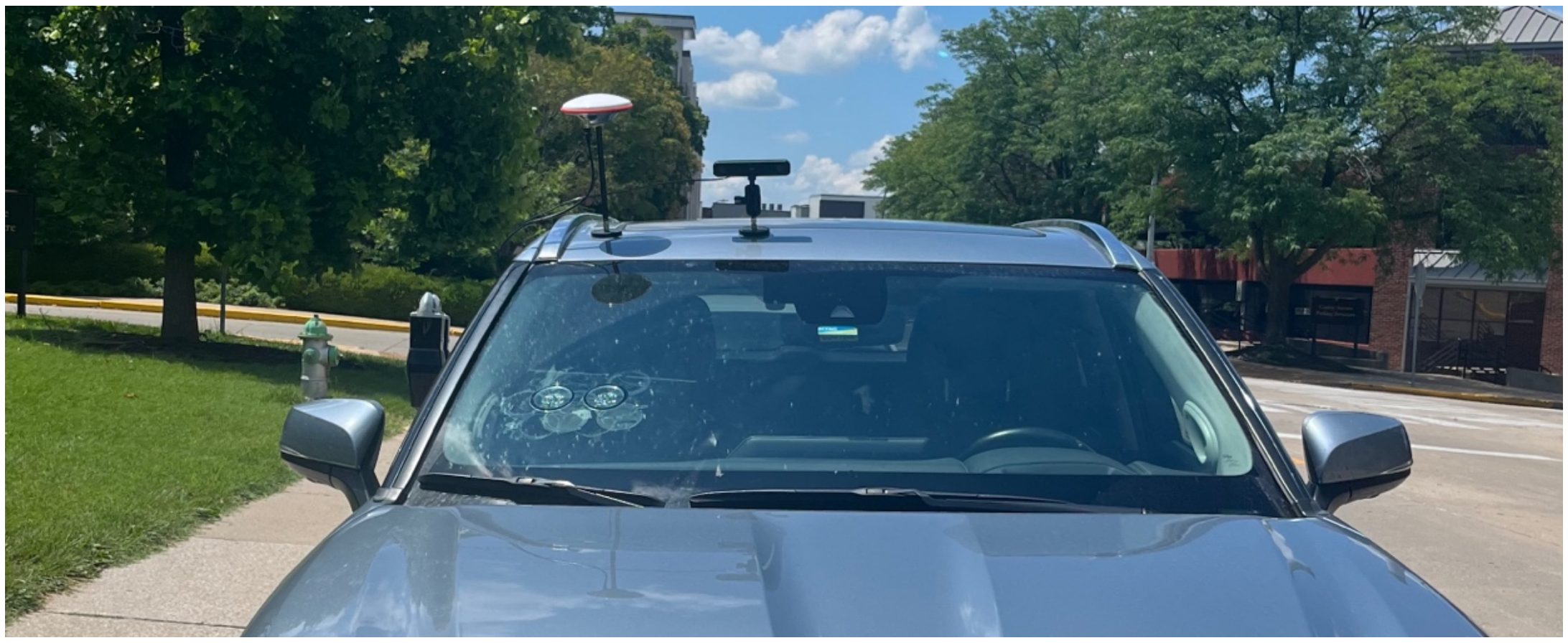

**FIGURE 6. Vehicle-mounted work zone data collection setup.**

All processing was performed offline on a shared laboratory workstation with two NVIDIA RTX A6000 GPUs, with segmentation and VLM inference each fitting on a single GPU; no cloud services were used. Ground truth was established through manual area mapping and per-item labeling: the four checklist areas were mapped to video timecodes by manual review, and each item was assigned a ground-truth verdict with timestamped evidence. The development zone is Zone 1 in the results; the two action-camera zones are Zones 2 and 3.

## Evaluation Protocol

### *Item Partition and Evaluable Items*

All measures are computed from a fixed item partition established before scoring, so no denominator is selected after the results are known. Each checklist item carries two independent tags: its feasibility class, qualitative, hybrid, pure measurement, or structural, and its ground-truth verdict from the three-annotator majority vote. The 46 items in the rater packet are the qualitative and hybrid items whose visual components a single pass is designed to answer. The 14 pure-measurement items are excluded because measurement is outside the scope of this study, and the 5 structural rows are excluded because they are roll-ups computed from other rows rather than independent judgments. Evaluable items are the rated items with a committed majority label against which a system verdict can be scored. A needs-human verdict can arise either by design, when measurement evidence is routed to human review, or under uncertainty, when a rated item is declined because evidence is insufficient. These two forms of deferral are reported separately.

### *Decision-Layer Measures*

Three measures characterize the decision layer and are reported separately because, in a safety audit, an incorrect compliant verdict and an unnecessary deferral do not carry the same cost. Coverage is the disposition of rated items into decided, deferred by design, deferred under uncertainty, and not applicable. The task-relevant summary is in-scope coverage, defined as decided items divided by the sum of decided and deferred-under-uncertainty items. By-design deferrals and not-applicable items are excluded because neither is a case the qualitative system is being asked to answer.

Accuracy on decided items is agreement with ground truth restricted to evaluable items the system actually answered, computed as correct divided by decided over the yes/no label space. It is reported overall and by module, so answer quality is read at the level of the mechanism that produced it. Items whose ground truth is not applicable are scored separately as a check on the deterministic logic layer and are not mixed into qualitative yes/no accuracy.

The false-compliant rate on critical items is reported as the primary safety-relevant measure; because ground-truth violations are rare in the pilot sample, it is read as an enumerated case count rather than a population rate. It is defined as the fraction of immediate-corrective-action items for which a violation is present in the ground truth but the system asserted compliance. A secondary rate using all decided critical items as the denominator is also reported.

### *Human-Agreement Baseline*

Human inter-annotator agreement is used as the reference because perfect agreement with a single annotator is not an appropriate target for checklist items that trained inspectors may judge differently. Three annotators independently labeled all checklist items in all three zones using yes, no, not applicable, and cannot tell. Pairwise Cohen’s kappa across the three annotator pairs defines a human agreement band, and the system is scored against the three-annotator majority vote using system-human kappa per zone.

All kappa values are computed over the same rated item set and nominal label space. Needs-human outputs are treated as abstentions rather than labels, so agreement is measured only over items on which a verdict was committed. Items with no majority label or a cannot-tell consensus are excluded as ambiguous. Because the committed item set per zone is small, kappa values are reported with sample sizes and read as signals rather than population estimates.

### *Reporting Discipline*

All prompt engineering and routing iteration was performed on the development zone alone. The final configuration, including a revision that re-routed several previously deferred items to track evidence to raise coverage, was fixed before either additional zone was processed. The study is therefore reported as a pilot evaluation across three zones rather than as a held-out benchmark. Decision-layer measures and kappa values are reported by zone and by module, with sample sizes attached. When a single item can materially change a rate, the value is presented as a signal rather than a population estimate, and the items behind each error and deferral are enumerated for traceability.

# RESULTS

Results are reported in two parts. The inter-annotator study is presented first, since it establishes the human agreement reference against which the system is read; the system evaluation follows, scored against the three-annotator majority vote on the same items.

## Inter-Rater Agreement

Three annotators labeled 46 field-judgeable checklist items in each of the three zones, 138 item-instances per annotator, with no missing responses. Pooled labels were 46% yes, 41% not applicable, 9% no, and 4% cannot tell. Table 1 reports pairwise Cohen's kappa. One annotator pair reached almost perfect agreement ($\kappa = 0.86$ pooled); both pairs involving the third annotator reached moderate agreement ($\kappa = 0.56$ and 0.58). All three annotators gave identical answers on 71% of item-instances.

**TABLE 1 Pairwise Inter-Annotator Agreement (Cohen's Kappa)**

| Annotator pair | Zone 1 | Zone 2 | Zone 3 | Pooled | Raw agreement |
| --- | --- | --- | --- | --- | --- |
| A1-A3 | 0.82 | 0.85 | 0.90 | 0.86 | 91% |
| A2-A3 | 0.52 | 0.74 | 0.47 | 0.58 | 75% |
| A1-A2 | 0.53 | 0.69 | 0.44 | 0.56 | 73% |

Disagreement was concentrated rather than uniform. On a small set of channelizer and taper visual-quality items, one annotator recorded compliant where the other two recorded violations, and the same annotator scoped device applicability differently on marginal cases. These items account for most of the gap between the highest and lowest pairwise kappa values.

## Coverage and Accuracy

Table 2 reports the disposition of the 46 rated items per zone and accuracy on decided items against the three-annotator majority vote. Three item-instances had no majority label or a cannot-tell consensus and were excluded as ambiguous. The system committed verdicts on 76% of rated item-instances and agreed with the majority label on 75.5% of those it decided: 89.5% on Zone 1, 60.0% on Zone 2, and 73.5% on Zone 3. Zone 1 is the development zone, so its figures are in-sample; Zones 2 and 3 were processed only after the configuration was frozen.

**TABLE 2 Per-Zone Coverage, Accuracy, and System-Human Agreement**

| | Zone 1 | Zone 2 | Zone 3 | All |
|---|---|---|---|---|
| Rated items | 46 | 46 | 46 | 138 |
| Deferred (needs-human) | 7 | 15 | 11 | 33 |
| - by design (geometric) | 6 | 7 | 7 | 20 |
| - under uncertainty | 1 | 8 | 4 | 13 |
| Decided | 39 | 31 | 35 | 105 |
| Coverage | 85% | 67% | 76% | 76% |
| In-Scope Coverage | 98% | 79% | 90% | 89% |
| Correct / scored | 34/38 | 18/30 | 25/34 | 77/102 |
| Accuracy on decided | 89.5% | 60.0% | 73.5% | 75.5% |
| $\kappa$ system-majority | 0.82 | 0.33 | 0.57 | 0.59 |

By-design deferrals were nearly constant at six or seven per zone; these are the hybrid items, which the annotators can judge visually but whose evidence the system routes to the unbuilt measurement pathway. Deferrals under uncertainty varied with the scene: one on Zone 1, eight on Zone 2, and four on Zone 3. The uncertainty deferrals include cases in which a single device produced multiple tracks with conflicting observations and the system declined rather than select among them.

Scored on the same items, label space, and abstention-exclusion rule as the inter-annotator comparison, system-majority agreement was $\kappa = 0.82$ on Zone 1 and $\kappa = 0.57$ on Zone 3, inside the human band of 0.56 to 0.86. On Zone 2 it was $\kappa = 0.33$, below the band.

**TABLE 3 Accuracy on Decided Items by Processing Module**

| Module | Zone 1 | Zone 2 | Zone 3 | All | Yes/no items | NA items |
|---|---|---|---|---|---|---|
| Rule | 10/10 | 9/10 | 11/12 | 30/32 | 0/2 | 30/30 |
| Device-track | 14/16 | 5/9 | 7/12 | 26/37 | 26/31 | 0/6 |
| Zone-conditioned | 8/10 | 4/10 | 6/8 | 18/28 | 17/25 | 1/3 |
| Clip | 2/2 | 0/1 | 1/2 | 3/5 | 3/4 | 0/1 |
| Geometric | — | — | — | deferred | — | — |
| Total | 34/38 | 18/30 | 25/34 | 77/102 | — | — |

Table 3 breaks accuracy out by module and label space; the clip row is the video-clip input pathway of the visual assessment module, used for flashing electronic displays, and the remaining rows correspond one-to-one to the four modules. The split reveals a division of labor the pooled figures conceal. The rule module was correct on 30 of 30 not-applicable determinations but on neither of its two yes/no verdicts, functioning as an applicability layer whose two errors include the critical-item cascade described below. The device-track module was the strongest visual judge, correct on 26 of 31 yes/no verdicts, while all six of its not-applicable errors are instances of the Zone 2 scene-gating fault. Several cells are small enough that a single item moves the rate. Zone 2 contained no changeable message sign and no arrow board. The system nonetheless committed verdicts on four items concerning those devices instead of resolving them to not applicable, because the applicability gates did not fire in the absence of a detection. These false-presence errors account for the majority of Zone 2's incorrect verdicts. Zone 2 is reported as captured; no correction was applied before scoring.

## Critical Items

Across the three zones the system decided 27 of 33 critical item-instances and was correct on 20, an accuracy of 74.1%, close to the overall rate on decided items; the critical items were not handled more reliably than the rest. Two critical items carried a ground-truth violation, and the system asserted one of them compliant, a violation-conditioned false-compliant rate of 1/2; measured against all decided critical instances, the rate is 1/27. The false-compliant error occurred on Zone 1: the final configuration re-routed the protective-vehicle item from deferral to track evidence, the resulting verdict was incorrect, and the checklist's conditional logic propagated the error into the roll-ahead-space item, which the system asserted compliant against a majority label of violation. The earlier, more conservative configuration deferred the protective-vehicle item, and under it the same zone produces no critical false-compliant verdict. The remaining six critical errors were in safer directions: three reported violations where the majority recorded compliance, two asserted verdicts on devices absent from Zone 2 as part of the scene-gating fault, and one resolved an applicable item to not applicable.

## Error Composition

The 25 incorrect verdicts fall into three groups. False-presence errors are the largest group, concentrated in Zone 2, with two ballast items showing the same pattern in Zones 1 and 3. Second, on four channelizer and taper visual-quality items, the system's compliant verdict matched the more lenient annotator against the two-to-one majority; these are the same items on which the annotators disagreed most. Third are perception misses, including an arrow-board lamp item and a message-sign functioning item on Zone 3, both reported as violations where the majority recorded compliance. The roll-ahead-space item was decided in two zones and wrong in both, asserted compliant against a ground-truth violation in Zone 1 and against not-applicable in Zone 2. The two occupancy items appear to share a weakness in the occupancy judgment itself rather than being isolated mistakes.

# DISCUSSION

## Human Agreement and Qualitative Feasibility

The human agreement band of $\kappa = 0.56$ to 0.86 was driven by a small subset of subjective visual-quality items on which trained annotators applied different defect standards, and the system's errors overlapped largely with those same disputed items. Automated performance should therefore be read against the human band rather than against perfect agreement. Checklist items scored inconsistently by experienced reviewers may also provide limited value as compliance records unless revised toward more observable criteria or deferred by policy.

On two of three zones, the system agreed with the majority vote about as strongly as the annotators agreed with one another. This indicates that the qualitative tier of the task is tractable: a fixed configuration transferred to scenes it had not been developed against and produced verdicts within the range of human disagreement. However, the three-zone pilot does not establish deployment-level reliability. The per-zone spread in system-human agreement, from 0.82 to 0.33, shows that transfer quality depends on scene composition in ways this pilot can expose but not quantify.

## Coverage as a Safety Parameter

The single critical false-compliant verdict did not arise from a perception failure on a difficult scene. It was introduced by a configuration revision whose purpose was to answer more items, and it propagated through the checklist's conditional logic from a non-critical item to a critical one. The earlier, more conservative configuration deferred the upstream item and made no critical error anywhere in the study. This shows that converting a deferral into an answer without a corresponding gain in evidence quality can move risk directly onto a safety-critical item. Deferral rate should therefore be treated as a safety parameter, set deliberately and audited when changed, rather than as a deficiency to be minimized. The cascade path further shows that rule items inherit the reliability of the observations beneath them. A rule layer that propagates verdicts should also propagate their uncertainty, which the current system does not do.

## Applicability Gating and Checklist Spatial Assumptions

The Zone 2 failure was not a misreading of a device but the assertion of verdicts about devices that were not in the scene. The applicability gates established absence through detector recall, which the perception layer identified as unreliable for some classes, and a single pass cannot fully distinguish a device that is absent from one that was occluded, out of frame, or missed. Gates should therefore require positive evidence that an item applies before a verdict is committed, and should defer when applicability itself is uncertain. Checklist interpretation also depends on matching field conditions to the areas defined in the inspection form, so area identification is itself a perception task that this study performed manually and that a deployed system would need to solve.

# LIMITATIONS

The evaluation is a pilot. Three zones and 102 scored item-instances constrain the reported figures, and all zones are daytime closed-lane configurations on similar roadway types. No statistical significance is claimed, and the reported rates should not be read as population estimates. The ground truth is also not a blind external gold standard. All three annotators belong to the project team, and no certified MoDOT inspector participated in labeling. On items where annotators disagreed, the majority vote reflects a defensible two-to-one judgment rather than a settled label.

The system depends on manual area mapping and on evidence captured from a single forward-facing pass. The time windows that scope each item's evidence were drawn by a human reviewing the video before processing, so the pipeline is automated downstream of a manual spatial index. Several items also require asserting absence, but a single pass cannot fully separate absence from non-observation. A device may be occluded, outside the field of view, on the opposite side of the roadway, or beyond the recorded extent of the pass, and missed devices can affect not-applicable cascades.

Some perception and classification issues remain. Despite overlapping frames, occasional identity instability still occurs, including track breaks across chunks and ID shifts within a chunk, so a single physical device may produce multiple tracks, and items depending on counts or per-device deduplication inherit this uncertainty. The reference-based classifier is limited by its closed vocabulary and reference bank: a device type absent from the bank is assigned to the nearest exemplar rather than flagged as unknown, and some types have too few exemplars for stable accuracy claims. Message-board reading is further affected by frame selection, because the closest crop frames are not always the most legible.

# FUTURE WORK

The central next step is enabling and validating the geometric module, which would address the largest block of by-design deferrals in the checklist. Measurement-dependent items include taper lengths, buffer lengths, channelizer spacings, roll-ahead distances, mounting heights, and lateral clearances. Along-track quantities can be estimated from the vehicle trajectory using GNSS, inertial data, visual odometry, and metric 3D reconstruction, while short-precision quantities can be supported by calibrated stereo depth and segmentation masks that isolate device pixels. Before any measured verdict is used, each measurement class must be validated against independent physical ground truth, and quantities with uncertainty near a regulatory threshold should defer to human review rather than produce an automatic verdict.

Broader evaluation is needed to support stronger claims about the qualitative tier. Future testing should include more zones, nighttime captures, additional closure types, and labeling by certified inspectors outside the project team. This would replace the internal majority vote with a stronger external reference and provide a more reliable estimate of per-zone variability.

Several near-term improvements follow directly from the reported failures. Applicability gates should require positive evidence that an item applies, with uncertain applicability routed to deferral. Rule verdicts should carry the uncertainty of the observations beneath them, so that a critical item defers when its antecedents are unclear. Stronger cross-chunk track association, a rejection threshold and fuller reference coverage for the classifier, and legibility-based frame selection for message boards would directly address items the system currently defers or misses.

## ACKNOWLEDGMENTS

The authors thank the Missouri Department of Transportation for making the Work Zone Inspection Checklist and related quality standards publicly available.

## DECLARATION OF GENERATIVE AI USE

Generative artificial intelligence tools were used to assist with language editing and formatting compliance. The study design, data collection, system development, analysis, and conclusions are the authors’ own, and the authors reviewed and verified all content, including all references.

## AUTHOR CONTRIBUTIONS

The authors confirm contribution to the paper as follows: study conception and design, data collection, analysis and interpretation of results, and draft manuscript preparation: all authors. All authors reviewed the results and approved the final version of the manuscript.